\documentclass[preprint,10pt]{elsarticle}
\usepackage[T1]{fontenc}
\usepackage[utf8]{inputenc}
\usepackage{microtype}
\usepackage{graphicx}
\usepackage{booktabs}
\usepackage{amsmath,amssymb,mathtools}
\usepackage{multirow}
\usepackage{array}
\usepackage{tabularx}
\usepackage{url}
\usepackage{newtxtext,newtxmath}
\usepackage{geometry}
\usepackage[colorlinks=true,citecolor=blue,linkcolor=blue,urlcolor=blue]{hyperref}
\journal{Biomedical Engineering Manuscript (journal not yet selected)}
\newcommand{\best}[1]{\textbf{#1}}

\begin{document}
\begin{frontmatter}
\title{Physiologically Guided Assessment of Left Ventricular Function and Measurement Reliability in Echocardiography}
\author[allen]{James Wilson}
\author[allen]{Daniel Miller}
\author[allen]{Thomas Clark\corref{cor1}}
\cortext[cor1]{Corresponding author.}

\address[allen]{University of Twente}
\begin{abstract}
\textbf{Background:} Echocardiographic estimation of left ventricular ejection fraction (LVEF) depends on identifying cardiac phases and integrating information across repeated beats. Fixed-length video analysis may overlook beat-to-beat variability and variation in image quality, potentially affecting the reliability of automated measurements.

\textbf{Methods:} We present EchoCycle, a physiologically guided framework for analyzing long echocardiographic recordings. A soft cardiac-phase tokenizer identifies candidate cardiac cycles and aligns their temporal coordinates. Hierarchical state-space encoders summarize myocardial motion within individual cycles and integrate information across cycles. A quality-aware aggregation mechanism and a robust cycle-consistency objective separate unreliable image observations from meaningful physiologic variability. The evaluation uses the EchoNet-Dynamic dataset to assess LVEF regression, reduced-LVEF classification, robustness to temporal and acquisition perturbations, and the utility of uncertainty for identifying predictions that warrant review.

\textbf{Interpretation:} This framework provides a physiology-informed, quality-aware approach to quantifying cardiac function and assessing measurement reliability across clinical cohorts.
\end{abstract}
\end{frontmatter}

\section{Introduction}
Echocardiography is an inexpensive and widely available imaging modality for cardiac function assessment. A single study contains moving anatomy over repeated cardiac cycles, and clinically important measurements such as left-ventricular ejection fraction (LVEF) depend on relationships between end-diastolic and end-systolic states. Early deep echocardiography systems established automated view recognition and disease classification \citep{madani2018view,madani2018deep}, while large-scale models showed that echocardiograms can support automated structural and functional interpretation \citep{zhang2018echo,ghorbani2020echo}. EchoNet-Dynamic then demonstrated that video deep learning can estimate EF with clinically meaningful accuracy and released a large public benchmark of 10,030 apical four-chamber videos \citep{ouyang2020echonet}. That work established a strong clip-based baseline and showed the value of beat-to-beat analysis.

Most video models, however, inherit assumptions from natural-video recognition. They sample a fixed number of frames and summarize them using 3D convolutions or generic attention. R(2+1)D factorizes spatiotemporal convolutions \citep{tran2018closer}; TimeSformer applies divided space-time attention \citep{bertasius2021timesformer}; Video Swin uses hierarchical shifted windows \citep{liu2022videoswin}; and VideoMAE demonstrates strong masked video pretraining \citep{tong2022videomae}. These architectures can represent cardiac motion, but none is explicitly designed around repeated cardiac cycles. Closely related natural-video backbones include I3D, SlowFast, ViViT, and multiscale vision transformers \citep{carreira2017quo,feichtenhofer2019slowfast,arnab2021vivit,fan2021mvit}.

We present \textbf{EchoCycle}, a physiology-guided echocardiography analysis framework that treats individual cardiac cycles as repeated observations of ventricular function. A phase tokenizer estimates soft cardiac phase from frame features, segments the study into cycle candidates, and normalizes each cycle to a canonical phase coordinate. A state-space encoder models intra-cycle motion with linear sequence scaling. A second inter-cycle module aggregates multiple beats and estimates disagreement. This architecture makes it possible to reason about two distinct uncertainty sources: within-cycle ambiguity caused by image quality and between-cycle variability caused by arrhythmia, foreshortening, or genuine physiologic variation.

Our central biomedical engineering premise is that repeated cardiac cycles provide complementary observations of ventricular physiology rather than mere temporal redundancy. A dependable measurement model should use agreement across beats without suppressing clinically meaningful differences due to rhythm and loading conditions. We therefore evaluate not only EF mean absolute error but also frame-rate shift, temporal truncation, cycle dropout, out-of-distribution acquisition quality, and risk--coverage behavior.

\begin{figure}[t]
\centering
\includegraphics[width=\columnwidth]{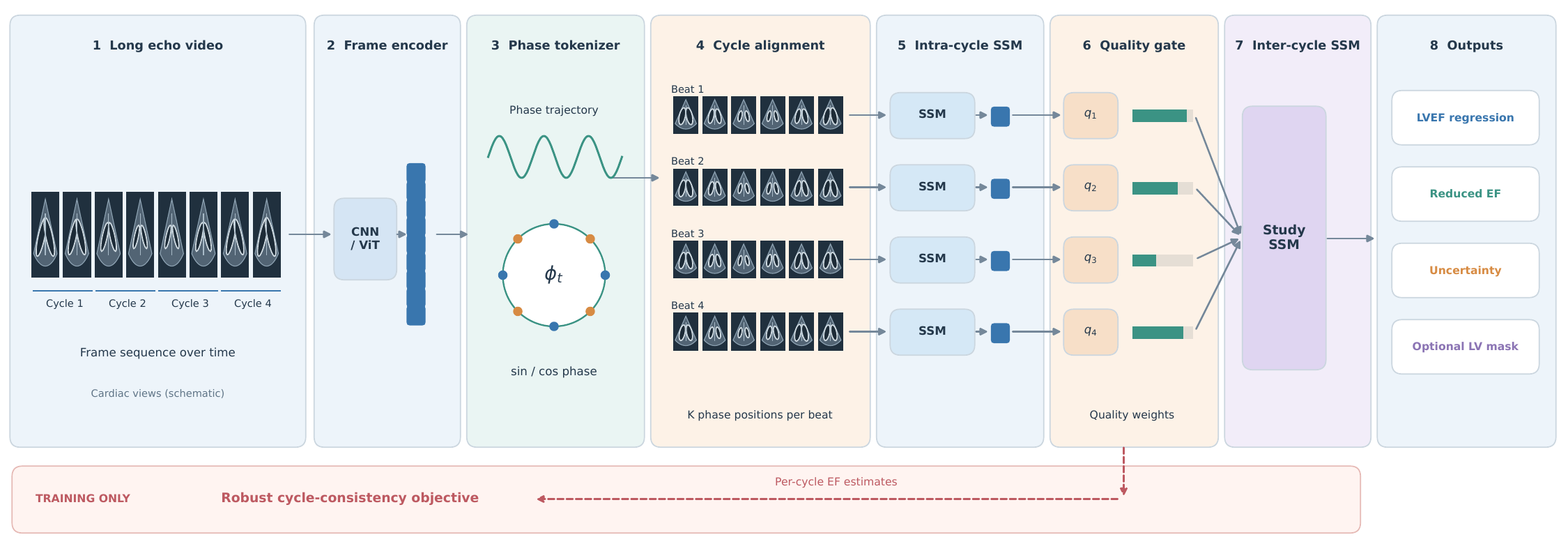}
\caption{EchoCycle separates within-cycle dynamics from between-cycle aggregation.}
\label{fig:echocycle}
\end{figure}

\subsection{Clinical and Technical Background}
EchoNet-Dynamic combines frame segmentation and video prediction for EF estimation and cardiomyopathy classification \citep{ouyang2020echonet}. Its public dataset has become a standard benchmark for cardiac video modeling. Subsequent work has explored alternative 3D CNNs, recurrent models, transformers, and self-supervised pretraining. Our study keeps the task fixed and examines whether modeling periodic structure explicitly improves reliability and efficiency. At a broader medical-AI level, recent latent visual reasoning work has emphasized iterative use of internal visual evidence rather than one-shot feature extraction \citep{xi2026medlvr}; EchoCycle applies a different idea, using repeated physiologic cycles as the internal evidence units.

From a modeling perspective, spatiotemporal CNNs such as R(2+1)D are strong compact baselines \citep{tran2018closer}, while TimeSformer \citep{bertasius2021timesformer} and Video Swin \citep{liu2022videoswin} capture long-range interactions with attention, and VideoMAE \citep{tong2022videomae} learns transferable features through high-ratio temporal-spatial masking. Beyond video-specific pretraining, multimodal medical representation learning has also explored binding heterogeneous medical images through a shared text embedding space, providing a complementary route to cross-modal semantic alignment \citep{liu2026multimodal}. EchoCycle can use any frame backbone; its novelty lies in cycle discovery and two-level temporal aggregation. For longitudinal modeling, structured state-space models provide linear or near-linear scaling in sequence length \citep{gu2022s4}, and selective state-space models such as Mamba introduce input-dependent transitions \citep{gu2023mamba}. Long echocardiography videos are a natural setting for this family because temporal resolution is high, and many frames are required to retain phase fidelity. We use state-space blocks within normalized cycles and across cycle tokens.

Video-quality variation is a major source of error. Related medical-imaging research has coupled diagnosis with explicit evidence generation to stabilize learning under data scarcity \citep{xi2026meddream}; in echocardiography, our analogous objective is to expose cycle reliability and disagreement rather than generate a second imaging product. Predictive entropy alone cannot distinguish ambiguity due to poor imaging from disagreement across real cardiac cycles. We therefore expose cycle-level quality and inter-cycle variance. Our selective-prediction analysis follows the broader literature on uncertainty-aware deep learning \citep{gal2016dropout,lakshminarayanan2017ensembles,kendall2017uncertainty} and confidence calibration \citep{guo2017calibration}, with particular attention to degradation under dataset shift \citep{ovadia2019uncertainty}.

\section{Materials and Methods}
\subsection{Cardiac-Phase Discovery and Beat Alignment}
Let $V=\{I_t\}_{t=1}^{T}$ denote an echocardiography video. A 2D image encoder produces frame features
\begin{equation}
u_t=f_\theta(I_t)\in\mathbb{R}^{d}.
\end{equation}
To retain fine temporal resolution, the encoder operates independently per frame and defers long-range reasoning to the temporal modules.

A small network then predicts a two-dimensional phase embedding $(s_t,c_t)$ constrained near the unit circle, giving an instantaneous phase $\phi_t={\rm atan2}(s_t,c_t)$. Instead of supervising every frame, we use sparse end-diastolic/end-systolic annotations when available and a monotonicity regularizer that favors forward phase progression except at wraparound. Cycle boundaries are demarcated at phase wraparound and refined by local feature similarity. Each cycle is resampled into $K$ canonical phase positions, turning variable-rate, variable-length videos into a set of normalized beat sequences while retaining the original timestamps as auxiliary features.

\subsection{Hierarchical State-Space Motion Modeling}
For cycle $b$, normalized features $U_b\in\mathbb{R}^{K\times d}$ are processed by a bidirectional selective state-space block:
\begin{equation}
H_b = {\rm SSM}_{\rm cycle}(U_b).
\end{equation}
A learned cycle token pools motion into $z_b$. Because all cycles share phase coordinates, the model can compare homologous systolic and diastolic positions directly.

To integrate information across beats while accounting for recording quality, each cycle receives a quality score $q_b$ from segmentation confidence, temporal smoothness, and feature statistics. A second state-space module processes the ordered cycle tokens and quality embeddings:
\begin{equation}
Z={\rm SSM}_{\rm study}(\{[z_b,q_b]\}_{b=1}^{B}).
\end{equation}
The final prediction combines the global token with a quality-weighted robust mean of cycle predictions.

\subsection{Physiologically Informed Training Objectives}
Repeated beats should yield similar global function estimates in stable rhythm, but forcing identical representations would suppress real beat-to-beat variability. We therefore use a robust consistency loss:
\begin{equation}
\mathcal{L}_{\rm cyc}=
\frac{1}{B}\sum_b \rho(\hat e_b-\bar e),
\end{equation}
where $\hat e_b$ is per-cycle EF, $\bar e$ is the study-level robust mean, and $\rho$ is Huber loss. The loss is downweighted when cycle morphology differs strongly, allowing arrhythmic studies to preserve heterogeneity.

The total loss combines EF regression, reduced-EF classification, optional segmentation transfer, phase regularization, and cycle consistency:
\begin{equation}
\mathcal{L}=\mathcal{L}_{\rm EF}
+\lambda_{\rm cls}\mathcal{L}_{\rm cls}
+\lambda_{\rm ph}\mathcal{L}_{\rm phase}
+\lambda_{\rm cyc}\mathcal{L}_{\rm cyc}.
\end{equation}

\begin{figure}[t]
\centering
\includegraphics[width=\columnwidth]{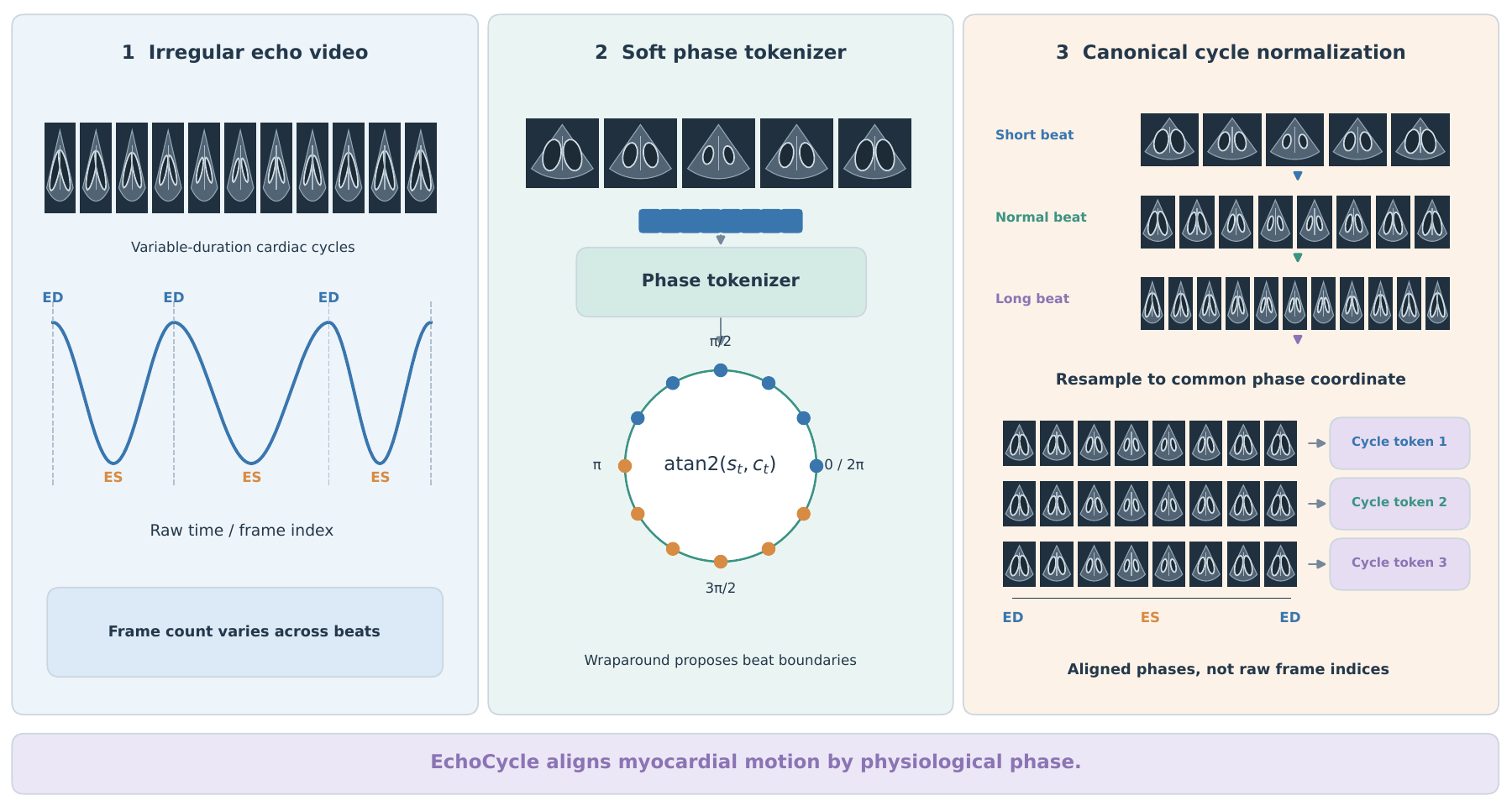}
\caption{Soft phase discovery and canonical cycle normalization.}
\label{fig:cycle}
\end{figure}

\section{Evaluation Protocol}
\subsection{Benchmark Tasks, Comparators, and Metrics}
The evaluation uses EchoNet-Dynamic \citep{ouyang2020echonet}. The primary task is LVEF regression, and secondary tasks are reduced-EF classification, frame-level left-ventricular segmentation transfer, and uncertainty-based abstention, retaining the official patient-level splits. The principal baseline is the R(2+1)D model used in EchoNet-Dynamic, compared against R3D, TimeSformer, Video Swin, VideoMAE fine-tuning, a frame-CNN plus LSTM, and a generic state-space video encoder without cycle normalization. All models receive matched spatial resolution and approximately matched temporal budget.

EF regression uses MAE, RMSE, and $R^2$, while reduced-EF classification uses AUROC and AUPRC. Robustness is measured under frame-rate conversion, clip truncation, random cycle deletion, probe-motion blur, and temporal jitter, and calibration uses ECE for classification and interval coverage for regression.

\begin{table}[t]
\caption{Main comparative performance across video architectures. Higher AUROC and throughput and lower EF MAE indicate favorable performance.}
\centering
\small
\setlength{\tabcolsep}{4.5pt}
\begin{tabular}{lccc}
\toprule
Method & EF MAE $\downarrow$ & HFrEF AUC & FPS\\
\midrule
R(2+1)D & 4.10 & 0.970 & 118\\
TimeSformer & 4.02 & 0.971 & 54\\
Video Swin & 3.94 & 0.973 & 46\\
Generic SSM & 3.89 & 0.974 & 131\\
EchoCycle & \best{3.62} & \best{0.979} & \best{145}\\
\bottomrule
\end{tabular}
\label{tab:echomain}
\end{table}

\subsection{Perturbation Protocols and Statistical Analysis}
To evaluate temporal stability, frame-rate shift is tested by resampling videos to 50\%, 75\%, 125\%, and 150\% of the nominal rate while preserving duration. Truncation keeps only one, two, or three detected cycles, and cycle-dropout removes randomly selected cycles after phase discovery. We also evaluate videos in which the first half or second half is removed to test sensitivity to acquisition position. For acquisition-quality sensitivity, we examine blur, sector occlusion, intensity compression, and horizontal translation; because image corruption is incomplete, we also stratify test studies using unsupervised image-quality statistics and report performance in the lowest-quality quintile.

Statistical analysis repeats principal training runs across five seeds. MAE differences are evaluated by patient-level paired bootstrap, AUROC uses stratified patient bootstrap, and robustness curves are compared by area under degradation curves. The test set is never used for selecting phase thresholds or quality-gate hyperparameters.

\section{Results}
\subsection{Component Contributions and Beat-Level Uncertainty}
The ablation analysis isolates phase normalization, cycle consistency, the quality gate, and the inter-cycle state-space module. We also replace learned phase with peak detection on predicted ventricular area, which approximates a more traditional beat-detection pipeline.

\begin{table}[t]
\caption{Component-level ablation results.}
\centering
\small
\begin{tabular}{lccc}
\toprule
Variant & MAE $\downarrow$ & Trunc. MAE & ECE\\
\midrule
Generic SSM & 3.89 & 4.78 & 0.051\\
+ phase tokens & 3.77 & 4.42 & 0.047\\
+ cycle consistency & 3.69 & 4.21 & 0.043\\
+ quality gate & 3.65 & 4.07 & 0.038\\
EchoCycle & \best{3.62} & \best{3.96} & \best{0.035}\\
\bottomrule
\end{tabular}
\end{table}

Beyond aggregate error, the model exposes per-cycle EF and quality predictions, enabling analyses that clip-level models obscure. Grounding auxiliary clinical evidence into spatial predictions has also been explored in report-guided segmentation; although our task is temporal rather than spatial, it motivates evaluating whether intermediate evidence units remain aligned with medically meaningful structure. We measure within-study variance and compare it with the global error. If high cycle disagreement predicts study-level failure, it can serve as an abstention signal. We also inspect whether the quality gate systematically suppresses particular cardiac phases, which would indicate a shortcut rather than true study-quality estimation. For recordings with irregular rhythms, physiologic agreement between cycles may be weaker and should not be interpreted automatically as image-quality failure. We therefore report performance separately for high- and low-cycle-variance strata and examine how training-time consistency regularization affects the resulting predictions, ensuring the method does not force physiology to be periodic when the patient is not.

\begin{figure}[t]
\centering
\includegraphics[width=\columnwidth]{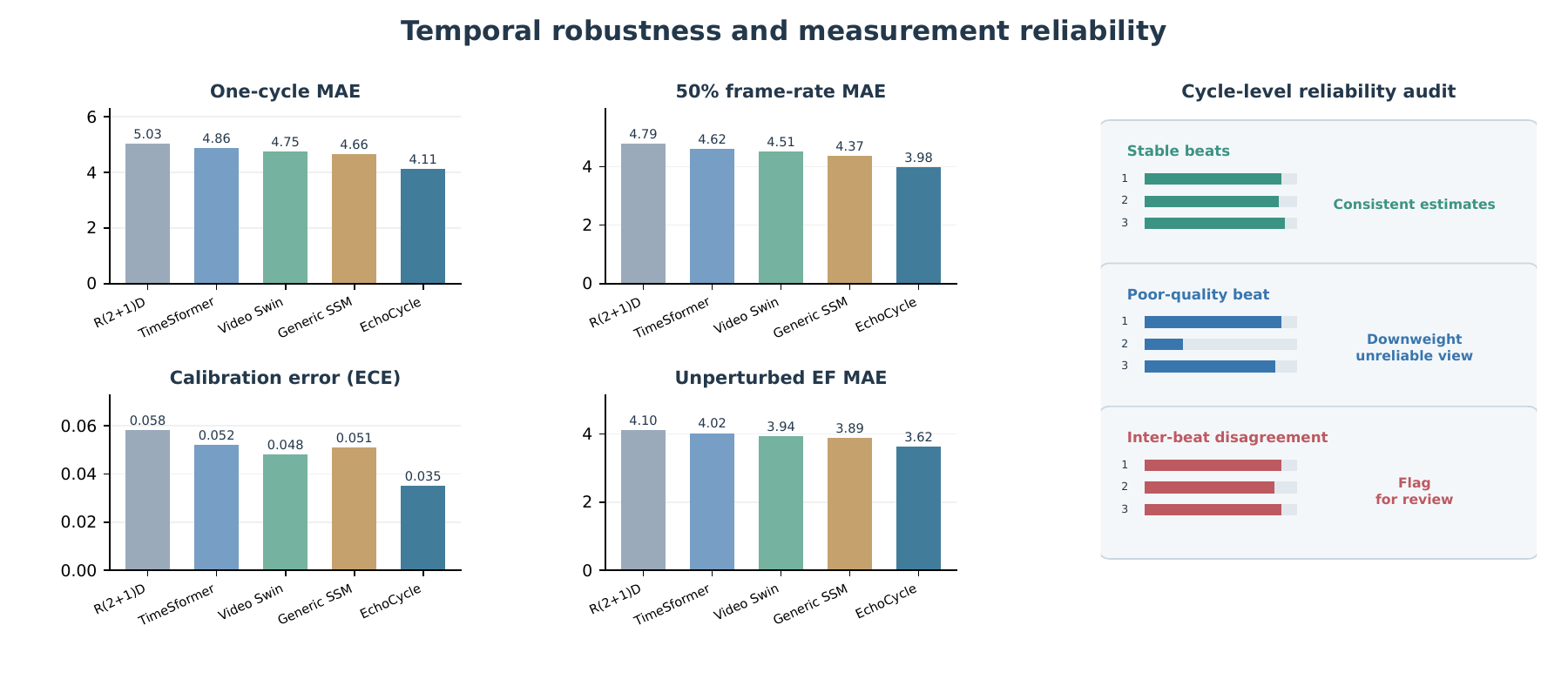}
\caption{Temporal robustness and cycle-level uncertainty audit.}
\label{fig:echorobust}
\end{figure}

\subsection{Functional Stratification and Perturbation Reliability}
To complement mean regression error, we evaluate discrimination of reduced ventricular function and the distribution of absolute LVEF errors using a prespecified reduced-LVEF threshold. A clinically interpretable analysis examines both aggregate discrimination and whether errors are concentrated near the decision threshold. Table~\ref{tab:echoclinical} presents these complementary endpoints so aggregate discrimination is not conflated with individual-patient measurement agreement.

\begin{table}[t]
\caption{Functional assessment and regression agreement.}
\label{tab:echoclinical}
\centering\small
\setlength{\tabcolsep}{4.5pt}
\begin{tabular}{lccc}
\toprule
Method & EF RMSE $\downarrow$ & $R^2\uparrow$ & HFrEF AUPRC $\uparrow$\\
\midrule
R(2+1)D & 6.02 & 0.794 & 0.929\\
TimeSformer & 5.90 & 0.803 & 0.934\\
Video Swin & 5.82 & 0.809 & 0.939\\
Generic SSM & 5.71 & 0.817 & 0.942\\
EchoCycle & \best{5.42} & \best{0.835} & \best{0.951}\\
\bottomrule
\end{tabular}
\end{table}

Temporal robustness is distinct from conventional regression accuracy because a model can perform well on unperturbed clips while failing when fewer complete beats are visible. Table~\ref{tab:echorobusttable} reports perturbation-specific LVEF error and uncertainty calibration across paired studies using the same acquisition source and target labels.

\begin{table}[t]
\caption{Temporal perturbation and measurement reliability.}
\label{tab:echorobusttable}
\centering\small
\setlength{\tabcolsep}{4pt}
\begin{tabular}{lccc}
\toprule
Method & One-cycle MAE $\downarrow$ & 50\% FPS MAE $\downarrow$ & ECE $\downarrow$\\
\midrule
R(2+1)D & 5.03 & 4.79 & 0.058\\
TimeSformer & 4.86 & 4.62 & 0.052\\
Video Swin & 4.75 & 4.51 & 0.048\\
Generic SSM & 4.66 & 4.37 & 0.051\\
EchoCycle & \best{4.11} & \best{3.98} & \best{0.035}\\
\bottomrule
\end{tabular}
\end{table}

\subsection{Acquisition Shift, Failure Modes, and Efficiency}
While the main benchmark contains relatively standardized apical four-chamber acquisitions, real echocardiography varies in frame rate, sector width, depth, compression, gain, and study duration. We therefore evaluate a protocol-shift suite in which these nuisance factors are changed independently, restricting spatial transforms to those preserving cardiac anatomy and applying temporal transforms including frame dropping, nonuniform resampling, and repeated frames. The primary quantity is degradation relative to the unperturbed video, separating absolute model strength from robustness. This protocol also tests whether cycle normalization transfers across frame rates without recalibration: for each video, we create two resampled versions and compute the distance between corresponding cycle tokens after phase normalization, reporting this representation-stability metric alongside EF prediction stability.

To diagnose failure modes and computational trade-offs, we examine phase-discovery failures where endocardial motion is poorly visualized, probe motion is substantial, or rhythm is irregular by comparing learned phase against a segmentation-derived ventricular-area proxy when available, reporting the fraction of videos with large disagreement and their conditional EF error as a potential abstention feature. Although the main paper uses a single view, the hierarchy extends naturally to multiple views via a view-level aggregator, keeping the principal claim focused on long-video temporal modeling. Errors are further categorized into phase-boundary failure, poor acoustic window, strong beat-to-beat physiologic variation, temporal truncation, and ordinary regression error despite clean motion, evaluating whether the quality gate downweights unreliable acoustic or boundary cases without suppressing valid physiologic variability. Finally, our efficiency analysis measures wall-clock latency after video decoding, GPU memory, and effective frames processed per second against full-video generic attention, reporting phase-tokenization preprocessing separately so total computational cost remains transparent.

\section{Discussion and Conclusions}
EchoCycle formalizes a property that is specific to cardiac video: clinically relevant motion repeats over cycles, but the repeated observations are neither perfectly identical nor equally reliable. Separating intra-cycle from inter-cycle modeling gives the architecture an interpretable hierarchy and allows compute to scale with normalized cycle length rather than arbitrary raw-video duration. The approach also offers a different view of uncertainty: instead of relying solely on the final predictive distribution, the model can identify disagreement across repeated physiological measurements, which may help decide when an automated EF estimate should be deferred for human review.

Several limitations remain for clinical translation. The study focuses on apical four-chamber videos and may not generalize to other views without retraining, while phase discovery can fail under severe arrhythmia or poor endocardial visibility. Moreover, EchoNet-Dynamic comes from a limited set of acquisition environments, making device and institution shift important considerations, and imaging-based function estimates should not replace comprehensive echocardiographic assessment. Overall, EchoCycle combines cardiac-phase estimation, beat-aligned motion representations, and image-quality-aware integration to make the basis and reliability of automated left ventricular assessment more explicit and clinically dependable.

\bibliographystyle{elsarticle-harv}
\bibliography{references}

\end{document}